\documentclass[conference]{IEEEtran}
\IEEEoverridecommandlockouts
\usepackage{graphicx,amsmath}
\usepackage{caption}
\usepackage[numbers,sort&compress]{natbib}
\usepackage{epstopdf}
\usepackage[colorlinks=true,urlcolor=blue,citecolor=black,linkcolor=black]{hyperref}

\title{
Observation-Driven Overtaking in Autonomous Racing Using Engagement Zones
}
\author{Malik Ali$^*$ \IEEEmembership{Student Member, IEEE},
	Aung Myat Khaung$^+$ \IEEEmembership{Student Member, IEEE},\\
	Nicholas M. Stiffler \IEEEmembership{Member, IEEE},
	and Krishna Bhavithavya Kidambi \IEEEmembership{Senior Member, IEEE}%
	\thanks{The authors are with the DaRC-ARMS Lab at University of Dayton, Dayton, OH 45469 USA.
		E-mail: alim37@udayton.edu, khaunga1@udayton.edu, nstiffler1@udayton.edu, kkidambi1@udayton.edu.}
}

\begin{document}

\maketitle
\begin{abstract}
We present an observation-driven overtaking framework that uses target observations collected during one lap to plan an overtaking maneuver for a subsequent lap.
Tracking confidence, ego motion, and track geometry identify a Region of Convergence (RoC), within which a Frenet-frame planner evaluates candidate paths subject to engagement zone constraints.
The selected path is evaluated using pure pursuit and three nonlinear model predictive control (NMPC) formulations with Enhanced Physics Model (EPM) as the optimizer internal model.
Across twenty two-vehicle simulation runs, all configurations complete the overtaking reference and fifteen finish ahead of the target.
No controller successfully overtakes at target speed-reference multiplier of $1.00$, while all four succeed at each tested multiplier from $1.10$ through $1.20$.
The results demonstrate that predicted path feasibility alone is insufficient to ensure successful overtaking.

\end{abstract} 

\section{Introduction}\label{sec:introduction}
Autonomous racing requires vehicles to operate near their handling limits while accounting for track geometry, vehicle dynamics, and the motion of competing vehicles~\cite{betz2022_racing_survey}.
Although minimizing lap completion time is a common objective in autonomous racing, head-to-head racing additionally requires decisions about where and when to overtake an opponent~\cite{baumann2024spliner}.
A successful overtake depends on reliable target observations, available track clearance, and the ability of the controller to execute the planned maneuver.

On a closed racing circuit, the ego vehicle can observe the motion of a target vehicle while following it around the track.
These observations provide information about target motion and the regions in which the target can be tracked reliably.
We investigate how observations collected during one lap can be used to identify an overtaking region and generate a feasible path for execution on a subsequent lap.

\begin{figure}[!t]
    \centering
    \includegraphics[width=\linewidth]{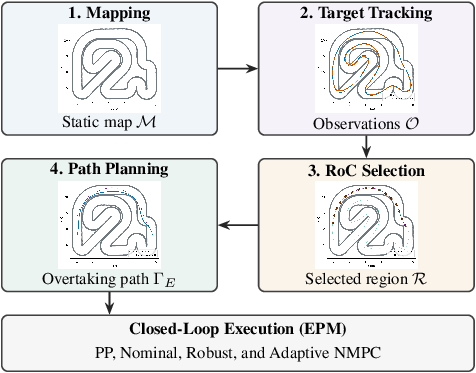}
    \caption{
        Overview of the observation-driven overtaking framework.
    }
    \label{fig:pipeline}
\end{figure}

Fig.~\ref{fig:pipeline} illustrates the proposed observation-driven overtaking framework.
The ego vehicle first constructs a map of the empty track and subsequently observes the target vehicle using LiDAR.
Tracking confidence, ego motion, and track geometry identify a Region of Convergence (RoC), within which engagement zones constructed from predicted target motion constrain candidate path generation in the Frenet frame.

The selected overtaking path is executed using pure pursuit and three nonlinear model predictive control (NMPC) formulations.
The Enhanced Physics Model (EPM)~\cite{ali2026cape} supports shared state estimation and motion prediction within the NMPC formulations.
This evaluation distinguishes the feasibility of a planned overtaking maneuver from the ability of the ego vehicle to realize it under different controllers and speed-reference settings.

The main contributions of this work are:
\begin{enumerate}
    \item An observation-driven region selection procedure that uses target tracking confidence, ego motion, and track geometry to identify an overtaking region.
    \item An engagement-constrained path planning procedure that evaluates a bounded set of Frenet candidate paths according to predicted vehicle clearance, curvature, and relative longitudinal progress.
    \item An evaluation of overtaking execution across four controller architectures and five ego speed-reference multipliers using a common learned vehicle dynamics model.
\end{enumerate}

\section{Related Work}\label{sec:related-work}
Predictive Spliner~\cite{baumann2024spliner} uses opponent observations to predict motion and plan a localized overtake within a Region of Collision.
Learning model predictive control (MPC) uses information from previous laps to improve racing performance~\cite{rosolia}.
Our approach instead uses observations from a preceding lap to select an overtaking region according to tracking confidence, ego speed, and track curvature.

Frenet-frame trajectory generation separates longitudinal progress from lateral displacement~\cite{werling2010frenet}.
Heading-dependent engagement zones~\cite{wolek2024engagement} motivate the representation of the target as a buffered oriented footprint.
We combine these concepts to evaluate candidate overtaking paths within the selected RoC.

Optimization-based racing controllers predict vehicle motion subject to track and actuator constraints~\cite{liniger}.
We adopt the controller formulations from CAPE~\cite{ali2026cape} and a state-space memory parameter estimator~\cite{arrafi2026epmmemory} to evaluate the realization of a common overtaking reference.
 
\section{Problem Statement}\label{sec:problem-statement}
We consider an ego vehicle following a target vehicle executing a repeatable driving policy on a closed track.
Given a track map $\mathcal{M}$ and target observations $\mathcal{O}$ collected during one lap, the objective is to identify an overtaking region and generate a feasible path for execution on a subsequent lap.

\begin{figure}[!t]
    \centering
    \includegraphics[width=\linewidth]{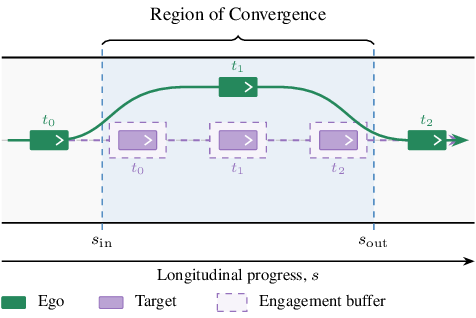}
    \caption{
        Conceptual overtaking maneuver within a Region of Convergence, showing paired vehicle footprints and target clearance buffers.
    }
    \label{fig:roc-concept}
\end{figure}

As illustrated in Fig.~\ref{fig:roc-concept}, let $s_E$ and $s_T$ denote the unwrapped longitudinal progress of the ego and target vehicles along a common track reference.
Relative progress is defined as
\begin{equation}
    \Delta s(t)=s_E(t)-s_T(t).
    \label{eq:relative_progress}
\end{equation}

The overtaking problem consists of selecting a Region of Convergence $\mathcal{R}=[s_{\mathrm{in}},s_{\mathrm{out}}]$ and generating an ego path $\Gamma_E$ satisfying track boundary, curvature, and predicted target clearance constraints.
A successful overtake requires
\begin{equation}
    \Delta s(t_{\mathrm{end}})>0,
    \label{eq:overtake-objective}
\end{equation}
where $t_{\mathrm{end}}$ denotes the termination time of the overtaking reference.

We hypothesize that incorporating target tracking confidence into region selection improves overtaking reliability relative to geometry-only selection.
We further hypothesize that geometric path feasibility alone is insufficient to ensure a successful overtake, which additionally depends on the realized vehicle response.

\section{Methodology}\label{sec:methodology}

\subsection{Mapping and Target Tracking}
\label{subsec:mapping-tracking}

Prior to observing the target vehicle, the ego vehicle traverses the empty track to construct a two-dimensional occupancy map $\mathcal{M}$ from LiDAR scans and odometry using SLAM Toolbox~\cite{macenski2021slamtoolbox}.
The inner and outer track boundaries extracted from the map define the available driving space and provide a common reference for target observations and path planning, as illustrated in Fig.~\ref{fig:pipeline}.

During the observation lap, live LiDAR measurements are compared against empty-track measurements recorded at nearby ego positions and headings.
Let $r_i^{\mathrm{base}}$ and $r_i^{\mathrm{live}}$ denote the baseline and live range measurements for beam $i$, respectively.
A potential target return satisfies
\begin{equation}
    r_i^{\mathrm{base}}
    -
    r_i^{\mathrm{live}}
    >
    \tau_r,
    \label{eq:background-rejection}
\end{equation}
where $\tau_r$ is the minimum range difference required for detection.
Potential target returns must lie within the track boundaries and away from the mapped walls.
Neighboring returns are grouped into candidate detections and screened according to beam count, range spread, and position relative to the ego vehicle.

The center of each accepted group provides a target position measurement in the map frame.
Association across successive observations uses a constant-velocity prediction and velocity estimate given by
\begin{equation}
    \begin{aligned}
        \hat{\mathbf{p}}_{T,k|k-1}
        &=
        \mathbf{p}_{T,k-1}
        +
        \hat{\mathbf{v}}_{T,k-1}\Delta t_k, \\
        \hat{\mathbf{v}}_{T,k}
        &=
        \frac{
            \mathbf{p}_{T,k}
            -
            \mathbf{p}_{T,k-1}
        }{
            \Delta t_k
        },
    \end{aligned}
    \label{eq:target-prediction}
\end{equation}
where $\mathbf{p}_{T,k}$ is the accepted target position, $\hat{\mathbf{v}}_{T,k}$ is the estimated target velocity, and $\Delta t_k$ is the interval between observations.
Candidate detections near the predicted position are favored during association, while repeated associations establish the target lock.

Each target observation is assigned a heuristic tracking confidence
\begin{equation}
    \begin{aligned}
        q_k ={}&
        0.40q_{\mathrm{lock}}
        +
        0.30q_{\mathrm{stability}} 
        +
        0.10q_{\mathrm{residual}}
        +
        0.10q_{\mathrm{wall}} \\
        &+
        0.05q_{\mathrm{beam}}
        +
        0.05q_{\mathrm{span}},
    \end{aligned}
    \label{eq:tracking-confidence}
\end{equation}
with $q_k$ limited to $[0,0.99]$.
The lock and stability terms quantify repeated target associations and agreement between detected and predicted positions, respectively.
The residual term accounts for the range difference from the empty-track surface, while the wall term reduces confidence in detections near mapped walls.
The beam and span terms quantify agreement with the expected number of target returns and their compactness in range, respectively.
The resulting confidence is a reliability score rather than a probability.
Missed observations temporarily retain the target estimate with reduced confidence.

Target positions and their associated tracking confidence values are recorded throughout the observation lap to form the observation set $\mathcal{O}$.
These observations are associated with the corresponding ego motion along the reference path to support region selection and subsequent prediction of target motion.

\begin{figure}[!t]
    \centering
    \includegraphics[width=.95\columnwidth]{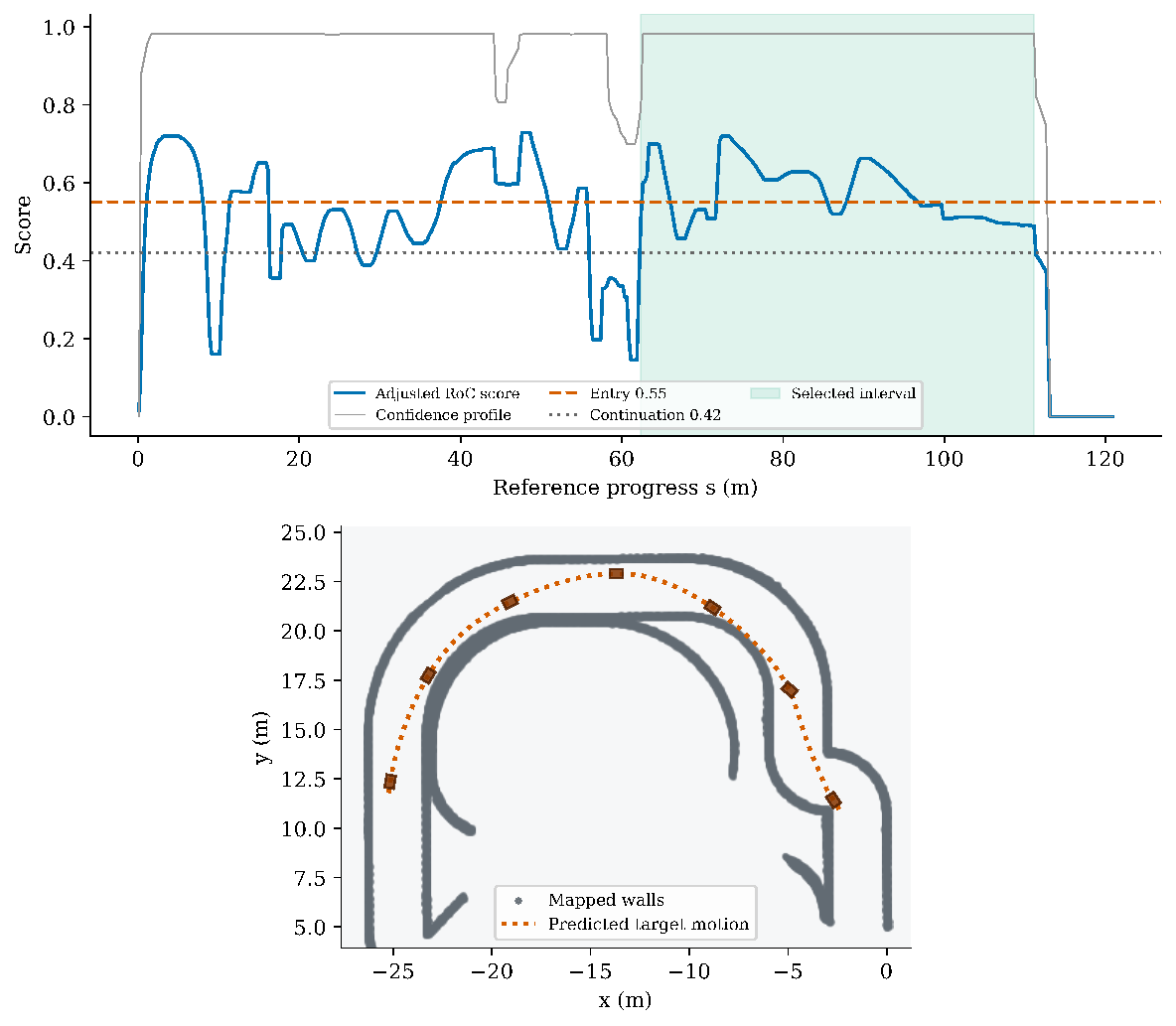}
    \caption{
        Confidence-based RoC selection and predicted target engagement geometry.
    }
    \label{fig:engagement-geometry}
\end{figure}

\subsection{Region of Convergence}
\label{subsec:roc}

Motivated by the localized overtaking approach of Predictive Spliner~\cite{baumann2024spliner}, we restrict the search for an overtaking maneuver to a selected interval along the reference path.
The observations collected during the observation lap are associated with the longitudinal track coordinate $s$ of the ego vehicle.
The reference path is discretized into spatial bins containing representative tracking confidence, ego speed, and target visibility.
Confidence is reduced where the target is observed less frequently, and neighboring observations are used to fill gaps and smooth the resulting spatial confidence profile $C(s)$.

At each reference position $s$, the estimated ego speed $v(s)$ determines the track interval traversed over a prediction horizon $T_H=6~\mathrm{s}$.
Let $\mathcal{C}_H(s)$ denote the recorded confidence values along this interval.
The horizon confidence statistic is defined as
\begin{equation}
    C_H(s)
    =
    w_m\operatorname{mean}(\mathcal{C}_H(s))
    +
    w_l\operatorname{percentile}_p(\mathcal{C}_H(s)),
    \label{eq:horizon-confidence}
\end{equation}
where $w_m=0.70$, $w_l=0.30$, and $p=20$.
The lower percentile accounts for sections with weaker target observations.

The suitability of a track position for overtaking is evaluated using
\begin{equation}
    \begin{aligned}
        S(s) ={}&
        \left[
            w_cC(s)
            +
            (1-w_c)C_H(s)
        \right] \cdot e^{-\beta v(s)T_H} \\
        &\cdot
        \left[
            w_\kappa e^{-\gamma|\kappa(s)|}
            +
            (1-w_\kappa)e^{-\gamma\kappa_H(s)}
        \right],
    \end{aligned}
    \label{eq:roc-score}
\end{equation}
where $\kappa(s)$ is the local track curvature and $\kappa_H(s)$ is the 75th percentile of absolute curvature over the predicted interval.
The weights $w_c=0.75$ and $w_\kappa=0.90$ emphasize present tracking confidence and local track curvature, respectively.
The parameter $\beta=0.010~\mathrm{m}^{-1}$ penalizes longer predicted travel distances, while $\gamma=3.0~\mathrm{m}$ penalizes higher track curvature.

Candidate regions are extracted using entry and continuation
thresholds of $0.55$ and $0.42$, respectively.
Short gaps are merged and regions below a minimum length
are discarded.
The RoC is selected according to
\begin{equation}
    \begin{aligned}
        J(\mathcal{R}_j)
        &=
        \ell_j
        \left(0.8\bar{S}_j+0.2S_j^{\max}\right), \\
        \mathcal{R}
        &=
        \underset{\mathcal{R}_j}{\arg\max}
        \;J(\mathcal{R}_j),
    \end{aligned}
    \label{eq:roc-selection}
\end{equation}
where $\ell_j$, $\bar{S}_j$, and $S_j^{\max}$ denote the
candidate length, mean score, and maximum score, respectively.
Fig.~\ref{fig:engagement-geometry} shows the resulting RoC.


\subsection{Engagement-Constrained Path Planning}
\label{subsec:path-planning}

\begin{figure}[!t]
    \centering
    \includegraphics[width=\linewidth]{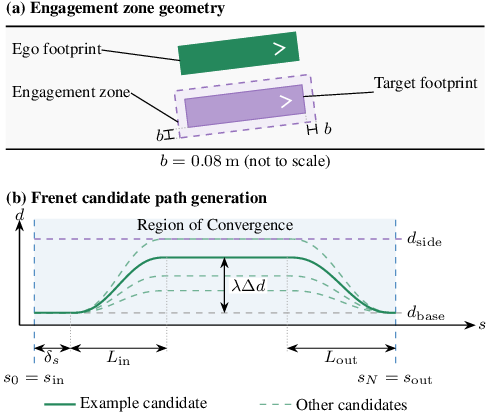}
    \caption{
        Engagement zone geometry and illustrative Frenet candidate paths, assuming $s_0=s_{\mathrm{in}}$ and $s_N=s_{\mathrm{out}}$.
    }
    \label{fig:engagement-frenet}
\end{figure}

Motivated by heading-dependent engagement geometry~\cite{wolek2024engagement}, the ego and target vehicles are represented by oriented rectangular footprints $\mathcal{F}_E(t)$ and $\mathcal{F}_T(t)$, respectively.
As illustrated in Fig.~\ref{fig:engagement-frenet}(a), an engagement zone $\mathcal{Z}_T(t)$ is constructed by expanding each side of the target footprint by a clearance margin $b=0.08~\mathrm{m}$.
The ego footprint must remain disjoint from the predicted engagement zone at each evaluated time instance, such that
\begin{equation}
    \mathcal{F}_E(t_i)
    \cap
    \mathcal{Z}_T(t_i)
    =
    \emptyset.
    \label{eq:engagement-constraint}
\end{equation}
A separating-axis test~\cite{gottschalk1996obb} evaluates this condition by projecting both rectangles onto their longitudinal and lateral axes.
The rectangles are disjoint if their projected intervals do not overlap along at least one of these axes.

Following Frenet-frame trajectory generation~\cite{werling2010frenet}, candidate overtaking paths are represented using longitudinal progress $s$ and lateral displacement $d$ relative to the reference path.
The lateral profile of a candidate path is defined as
\begin{equation}
    \begin{aligned}
        d(s) ={}&
        d_{\mathrm{base}}(s)  +
        \lambda h(u_{\mathrm{in}})
        h(u_{\mathrm{out}})
        \left[
            d_{\mathrm{side}}(s)
            -
            d_{\mathrm{base}}(s)
        \right],
    \end{aligned}
    \label{eq:lateral-profile}
\end{equation}
where $d_{\mathrm{base}}(s)$ is the recorded ego lateral position and $d_{\mathrm{side}}(s)$ is the available lateral track limit after accounting for vehicle dimensions and wall clearance.
The parameter $\lambda$ scales the displacement toward the selected side.
The quintic transition function
\begin{equation}
    h(u)
    =
    10u^3-15u^4+6u^5,
    \qquad u\in[0,1],
    \label{eq:quintic-transition}
\end{equation}
provides smooth transitions in the lateral blending function through zero first and second derivatives at its endpoints.

The normalized progress through each transition is defined as
\begin{equation}
    \begin{aligned}
        u_{\mathrm{in}}
        &=
        \operatorname{clip}_{[0,1]}
        \left(
            \frac{s-s_0-\delta_s}
            {L_{\mathrm{in}}}
        \right), \\
        u_{\mathrm{out}}
        &=
        \operatorname{clip}_{[0,1]}
        \left(
            \frac{s_N-s}
            {L_{\mathrm{out}}}
        \right),
    \end{aligned}
    \label{eq:path-transitions}
\end{equation}
where $s_0$ and $s_N$ denote the candidate path entry and exit coordinates.
The parameter $\delta_s$ shifts the initiation of the outward transition, while $L_{\mathrm{in}}$ and $L_{\mathrm{out}}$ determine the outward and return transition lengths.
Fig.~\ref{fig:engagement-frenet}(b) illustrates candidate profiles for a constant available lateral displacement $\Delta d=d_{\mathrm{side}}-d_{\mathrm{base}}$.

The resulting lateral profile is transformed into map coordinates using
\begin{equation}
    \mathbf{p}(s)
    =
    \mathbf{r}(s)
    +
    d(s)\mathbf{n}(s),
    \label{eq:frenet-transformation}
\end{equation}
where $\mathbf{r}(s)$ is the reference path and $\mathbf{n}(s)$ is its unit normal vector.
Varying the overtaking side, lateral displacement, and transition parameters produces a set of candidate paths $\mathcal{P}$, which are smoothed prior to feasibility evaluation.

Each candidate path is discretized into positions $\{\mathbf{p}_i\}_{i=0}^{N}$ and assigned elapsed travel times using a fixed planning speed $v_{\mathrm{plan}}$.
The predicted arrival time at position $\mathbf{p}_i$ is
\begin{equation}
    t_i
    =
    \frac{1}{v_{\mathrm{plan}}}
    \sum_{j=1}^{i}
    \left\|
        \mathbf{p}_j-\mathbf{p}_{j-1}
    \right\|_2.
    \label{eq:planning-time}
\end{equation}
Recorded target observations are aligned with the path entry and interpolated at the predicted arrival times.
The last measured target motion is extrapolated when the prediction extends beyond the recorded observations.
This prediction assumes similar target driving behavior during the observation and execution laps.

Each candidate path is evaluated for engagement zone clearance, wall clearance, and path curvature.
Wall clearance is evaluated at the corners of the ego footprint, while curvature is estimated from changes in heading along reference progress.
The engagement constraint in Eq.~\eqref{eq:engagement-constraint} is evaluated at successive predicted vehicle positions.
The candidate must additionally satisfy the predicted overtaking requirements
\begin{equation}
    \begin{aligned}
        \widehat{\Delta s}_N
        &\geq m_{\mathrm{pass}},  \qquad 
        \widehat{\Delta s}_N
        -
        \widehat{\Delta s}_0
        &\geq g_{\mathrm{min}},
    \end{aligned}
    \label{eq:predicted-overtake}
\end{equation}
where $\widehat{\Delta s}_0$ and $\widehat{\Delta s}_N$ denote the predicted initial and final longitudinal lead, respectively.
The parameters $m_{\mathrm{pass}}$ and $g_{\mathrm{min}}$ specify the required final lead and minimum relative progress gain.
Candidates satisfying these requirements and the geometric constraints form the feasible path set $\mathcal{P}_{\mathrm{feas}}$.

The feasible candidates are evaluated using a weighted cost accounting for path length, mean squared curvature, target proximity, wall clearance penalties, and overtaking shortfall.
The cost additionally rewards predicted longitudinal advantage over the target.
The selected overtaking path is
\begin{equation}
    \Gamma_E
    =
    \underset{\Gamma_j\in\mathcal{P}_{\mathrm{feas}}}{\arg\min}
    \;
    J_{\mathrm{path}}(\Gamma_j),
    \label{eq:path-selection}
\end{equation}
where $J_{\mathrm{path}}$ denotes the cost of a candidate path $\Gamma_j$.
The selected path provides the reference positions, headings, and expected arrival times for closed-loop execution.

\subsection{Closed-Loop Execution}\label{subsec:closed-loop-execution}
During the execution lap, the ego switches to the selected overtaking path $\Gamma_E$ near the RoC entry while the target follows its nominal route.
Execution terminates at the final point of the overtaking reference.

EPM~\cite{ali2026cape} incorporates slip angles, dynamic load transfer, load-sensitive tire forces, and actuator dynamics.
Its parameter estimator combines state-space memory and recurrent encoding~\cite{arrafi2026epmmemory}, using histories of longitudinal velocity, lateral velocity, yaw rate, and measured throttle and steering feedback to estimate tire and drivetrain parameters.

The controller formulations are adopted from CAPE~\cite{ali2026cape}.
Pure pursuit~\cite{coulter} determines steering from a look-ahead point, while nominal NMPC retains its initialized model parameters.
Robust NMPC adjusts margins according to prediction discrepancies, and adaptive NMPC updates selected model parameters within predefined bounds.
EPM supports state estimation for all four controllers and motion prediction within the NMPC formulations, which account for actuator response, steering constraints, and predicted target motion.

LiDAR tracking supplies the target observations used for region selection and path planning.
During the controller comparison, target positions are obtained from the simulator through ROS~2.
 
\section{Results}\label{sec:results}
\subsection{Experimental Setup}\label{subsec:experimental-setup}
Experiments use the F1TENTH digital twin in AutoDRIVE Simulator~\cite{samak2021autodrive} on the ETHZ track, with Unity, NVIDIA PhysX, and ROS~2.
EPM is retrained using $5{,}062$ samples of vehicle motion and actuator data collected over eight pure pursuit laps, partitioned into five training, two validation, and one testing lap.
Following the baseline lap, throttle setpoints vary from $0.105$ to $0.135$ and steering gains from $0.98$ to $1.02$.
Bounded sinusoidal perturbations are applied to both commands, with steering perturbations suppressed during sharp turns.

Each controller executes the same overtaking reference at speed-reference multipliers $\alpha$ from $1.00$ to $1.20$ in increments of $0.05$, yielding twenty runs with one run per configuration.
Overtaking success is determined by Eq.~\eqref{eq:overtake-objective}.
Time to overtake measures the interval from overtaking mode entry to the first recorded positive longitudinal lead, while full lap completion time includes the approach.
Tracking error is quantified using the sample root mean square (RMS) reference-point distance.

\subsection{Overtaking Execution}\label{subsec:overtaking-execution}
\begin{figure}[!t]
    \centering
    \includegraphics[width=.9\columnwidth]{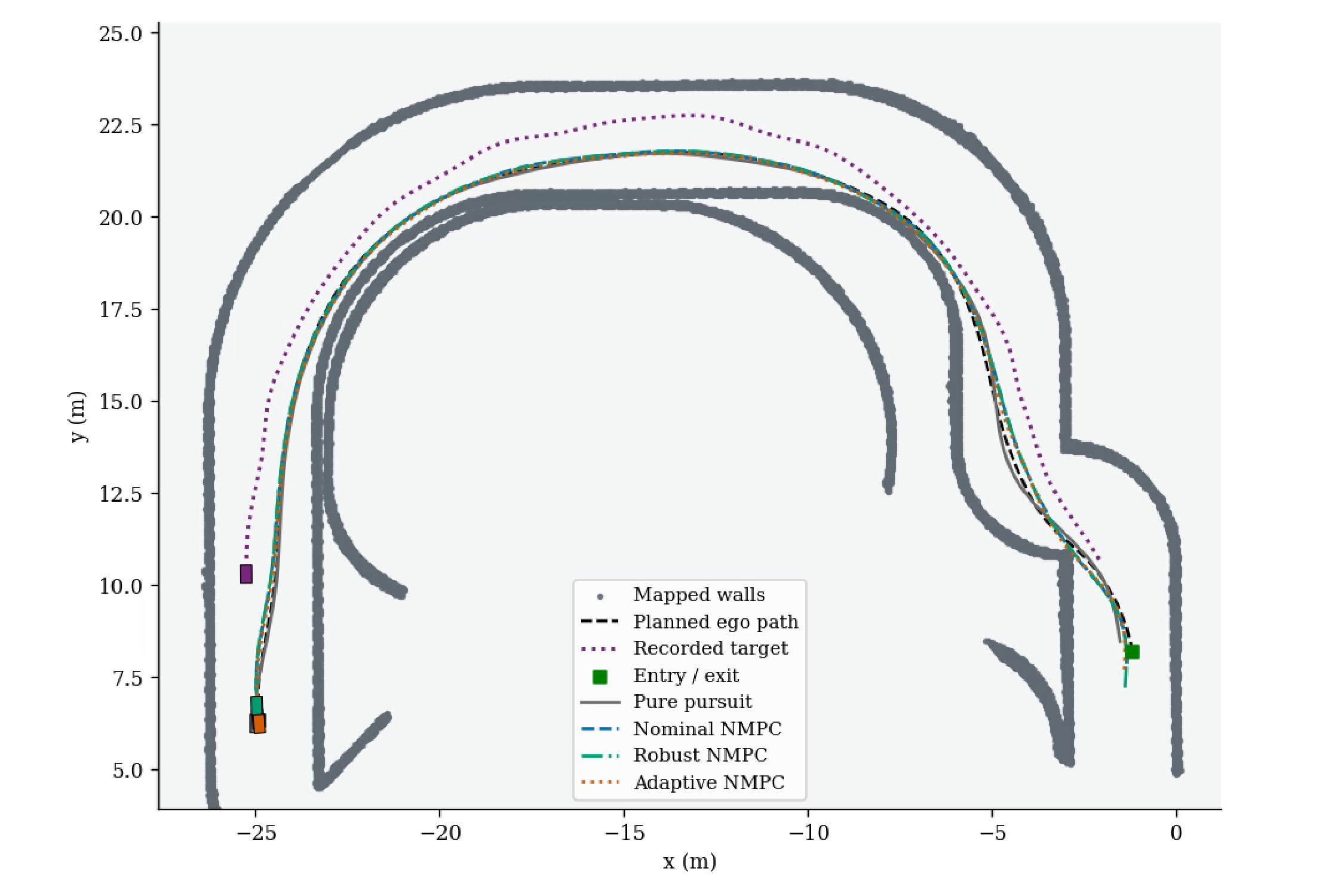}
    \caption{
    Planned ego path, recorded target trajectory, and executed ego trajectories at $\alpha=1.15$.
    }
    \label{fig:planned-path}
\end{figure}

The observation-driven region selection procedure identifies the overtaking interval shown in Fig.~\ref{fig:engagement-geometry}.
Within this interval, the planner generates an overtaking reference satisfying the predicted engagement and geometric constraints described in Section~\ref{subsec:path-planning}.
Fig.~\ref{fig:planned-path} compares the planned ego path, recorded target trajectory, and measured ego trajectories for the four controllers at $\alpha=1.15$.

All four controllers finish ahead of the target, with final leads ranging from $3.69$ to $4.12~\mathrm{m}$ and RMS reference-point distances from $0.118$ to $0.148~\mathrm{m}$.
Although the controllers execute the same reference, their closed-loop responses produce differences in the realized trajectories and final longitudinal leads.

\subsection{Overtaking Performance}\label{subsec:overtaking-performance}
\begin{figure}[!t]
    \centering
    \includegraphics[
        width=\columnwidth
    ]{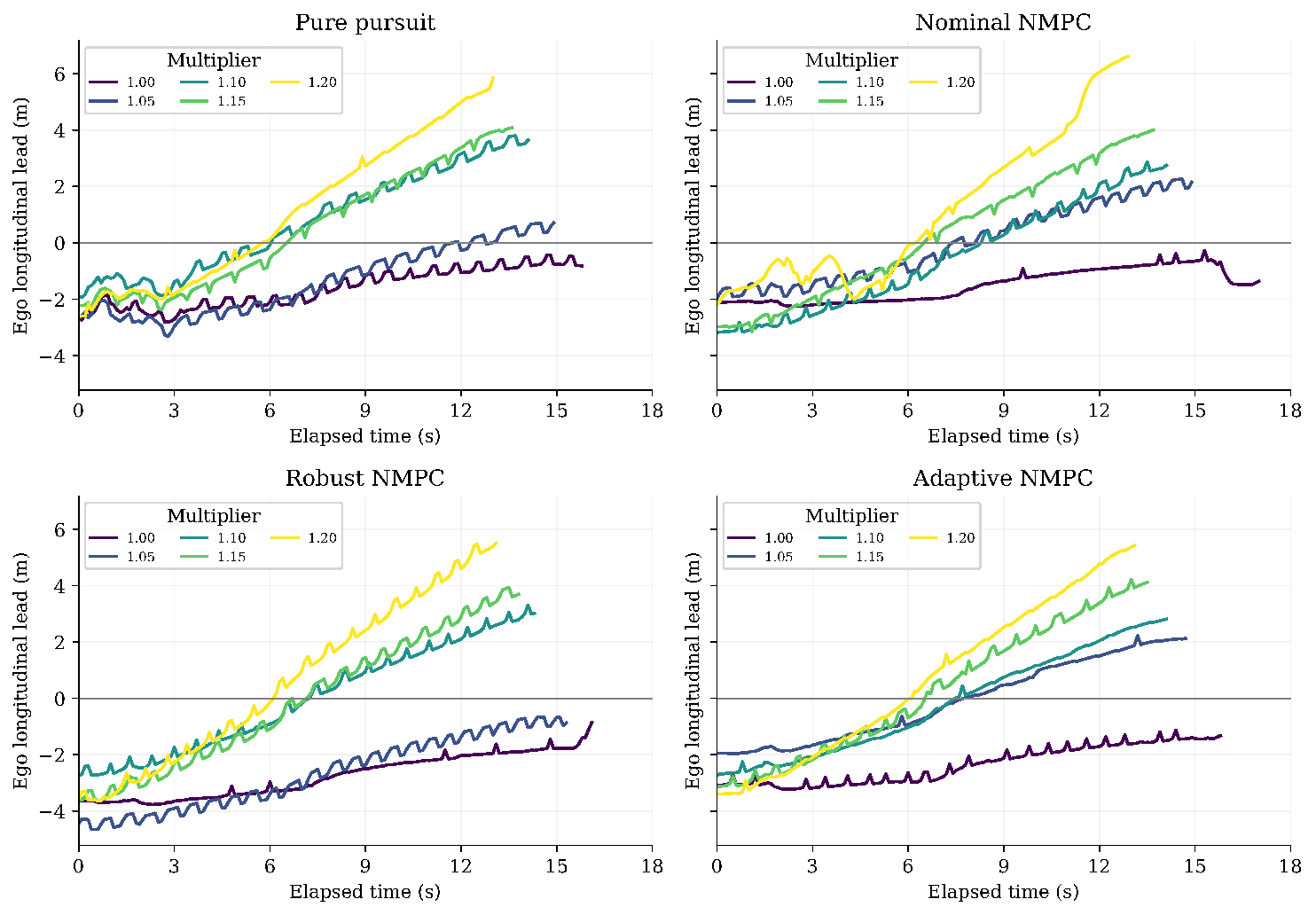}
    \caption{
        Relative longitudinal progress during engagement across the twenty evaluated configurations.
    }
    \label{fig:relative-progress}
\end{figure}

All twenty runs complete the overtaking reference, with fifteen satisfying Eq.~\eqref{eq:overtake-objective}.
As shown in Fig.~\ref{fig:relative-progress}, none of the controllers finishes ahead at $\alpha=1.00$.
At $\alpha=1.05$, pure pursuit, nominal NMPC, and adaptive NMPC successfully overtake, while robust NMPC finishes $0.87~\mathrm{m}$ behind the target.
All four controllers succeed at each tested multiplier from $1.10$ through $1.20$.

Although the selected path satisfies the predicted feasibility checks, five runs terminate with the ego behind the target.
The differing outcomes at $\alpha=1.05$ illustrate the importance of closed-loop execution under a common speed-reference multiplier.
These results support the hypothesis that predicted geometric feasibility alone is insufficient to ensure successful overtaking.

\subsection{Controller Performance}\label{subsec:controller-performance}
\begin{figure}[!t]
    \centering
    \includegraphics[width=\columnwidth]{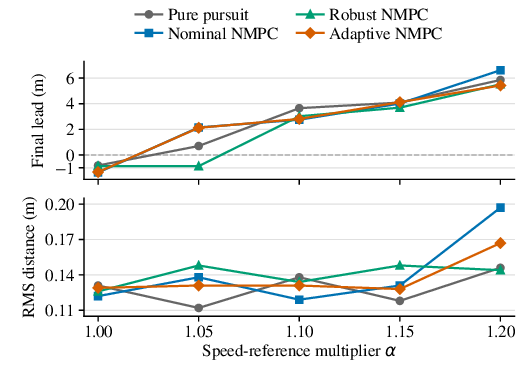}
    \caption{
        Final longitudinal lead and sample RMS reference-point distance across the evaluated speed-reference multipliers.
    }
    \label{fig:controller-performance}
\end{figure}

Fig.~\ref{fig:controller-performance} compares final longitudinal lead and RMS reference-point distance across the evaluated speed-reference multipliers.
Each controller achieves its largest final lead at $\alpha=1.20$.
At this setting, nominal NMPC achieves the largest final lead of $6.61~\mathrm{m}$.

At $\alpha=1.20$, pure pursuit achieves the shortest time to overtake at $5.8~\mathrm{s}$, while nominal NMPC achieves the shortest full lap completion time of $39.40~\mathrm{s}$.
These results distinguish the time required to move ahead of the target from the time required to complete the approach and overtaking maneuver.

At the same multiplier, robust NMPC achieves the lowest RMS reference-point distance of $0.144~\mathrm{m}$, whereas nominal NMPC produces the largest distance of $0.197~\mathrm{m}$.
The relative performance of the controllers therefore depends on whether the objective is overtaking time, final lead, lap completion time, or reference tracking.
 
\section{Conclusion}\label{sec:conclusion}
The proposed framework uses observations from one lap to select an overtaking region and generate an engagement-constrained path for subsequent execution.
Fifteen of twenty evaluated configurations successfully overtake, supporting the hypothesis that predicted geometric feasibility alone is insufficient to ensure overtaking success.

The current evaluation is limited to one simulated circuit, a repeatable target policy, and one target agent run per configuration.
Further evaluation is needed to quantify the benefit of
incorporating target tracking confidence into overtaking
region selection.
Further validation should consider varying circuits, multiple target vehicles, target behaviors, initial relative positions, and observation conditions.
 

\section*{AI Disclaimer}
AI-assisted tools were used to support manuscript drafting, editing, organization, and LaTeX figure preparation.
The authors reviewed the generated content and retain full responsibility for the methodology, experimental results, and conclusions presented in this work.
\bibliographystyle{plainnat}
\bibliography{references}

@string{computer     = {IEEE Computer}}

@string{icra         = {Proc. IEEE International Conference on Robotics and Automation}}

@string{isaac        = {Proc. International Symposium on Algorithms and Computation}}

@string{computer      = {IEEE Computer}}

@string{icra          = {Proc. IEEE International Conference on Robotics and Automation}}

@string{isaac         = {Proc. International Symposium on Algorithms and Computation}}

@misc{ali2026cape,
  author = {Ali, Malik and Arrafi, Musabbir Ahmed
            and Stiffler, Nicholas M.
            and Kidambi, Krishna Bhavithavya},
  title = {\href{https://arxiv.org/abs/2606.05480}
           {{CAPE}: Control Algorithm Performance
           Evaluation under Learned Vehicle Dynamics Models}},
  howpublished = {arXiv preprint},
  year = {2026}
}

@misc{arrafi2026epmmemory,
  author       = {Arrafi, Musabbir Ahmed and Ali, Malik and Stiffler, Nicholas M. and Kidambi, Krishna Bhavithavya},
  title        = {\href{https://arxiv.org/abs/2605.08489v2}{{DynSSM}: A Physics-Aware State-Space Memory Framework for Learning Vehicle Dynamics}},
  howpublished = {arXiv preprint},
  year         = {2026}
}

@article{baumann2024spliner,
  author  = {Baumann, Nicolas and Ghignone, Edoardo and Hu, Cheng and Hildisch, Benedict and H{\"a}mmerle, Tino and Bettoni, Alessandro and Carron, Andrea and Xie, Lei and Magno, Michele},
  title   = {\href{https://ieeexplore.ieee.org/document/10806660}{{Predictive Spliner}: Data-Driven Overtaking in Autonomous Racing Using Opponent Trajectory Prediction}},
  journal = {IEEE Robotics and Automation Letters},
  year    = {2025},
  volume  = {10},
  number  = {2},
  pages   = {1816--1823}
}

@article{betz2022_racing_survey,
  author  = {Betz, Johannes and Zheng, Hongrui and Liniger, Alexander and Rosolia, Ugo and Karle, Phillip and Behl, Madhur and Krovi, Venkat and Mangharam, Rahul},
  title   = {\href{https://ieeexplore.ieee.org/document/9790832}{Autonomous Vehicles on the Edge: A Survey on Autonomous Vehicle Racing}},
  journal = {IEEE Open Journal of Intelligent Transportation Systems},
  year    = {2022},
  volume  = {3},
  pages   = {458--488}
}

@techreport{coulter,
  author       = {Coulter, R. Craig},
  title        = {\href{https://publications.ri.cmu.edu/implementation-of-the-pure-pursuit-path-tracking-algorithm}{Implementation of the Pure Pursuit Path Tracking Algorithm}},
  institution  = {Carnegie Mellon University Robotics Institute},
  number       = {CMU-RI-TR-92-01},
  year         = {1992}
}

@inproceedings{gottschalk1996obb,
  author    = {Gottschalk, Stefan and Lin, Ming C. and Manocha, Dinesh},
  title     = {\href{https://dl.acm.org/doi/10.1145/237170.237244}{{OBBTree}: A Hierarchical Structure for Rapid Interference Detection}},
  booktitle = {Proceedings of the 23rd Annual Conference on Computer Graphics and Interactive Techniques},
  year      = {1996},
  pages     = {171--180}
}

@article{liniger,
  author       = {Liniger, Alexander and Domahidi, Alexander and Morari, Manfred},
  title        = {\href{https://doi.org/10.1002/oca.2123}{Optimization-Based Autonomous Racing of 1:43 Scale {RC} Cars}},
  journal      = {Optimal Control Applications and Methods},
  year         = {2015},
  volume       = {36},
  number       = {5},
  pages        = {628--647},
  doi          = {10.1002/oca.2123}
}

@article{macenski2021slamtoolbox,
  author  = {Macenski, Steve and Jambrecic, Ivona},
  title   = {\href{https://joss.theoj.org/papers/10.21105/joss.02783}{{SLAM} Toolbox: {SLAM} for the Dynamic World}},
  journal = {Journal of Open Source Software},
  year    = {2021},
  volume  = {6},
  number  = {61},
  pages   = {2783}
}

@article{rosolia,
  author       = {Rosolia, Ugo and Borrelli, Francesco},
  title        = {\href{https://ieeexplore.ieee.org/document/8896988}{Learning How to Autonomously Race a Car: A Predictive Control Approach}},
  journal      = {IEEE Transactions on Control Systems Technology},
  year         = {2020},
  volume       = {28},
  number       = {6},
  pages        = {2713--2719}
}

@inproceedings{samak2021autodrive,
  title={\href{https://dl.acm.org/doi/10.1145/3483845.3483846}{Autodrive simulator: A simulator for scaled autonomous vehicle research and education}},
  author={Samak, Tanmay Vilas and Samak, Chinmay Vilas and Xie, Ming},
  booktitle={Proceedings of the 2021 2nd international conference on control, robotics and intelligent system},
  pages={1--5},
  year={2021}
}

@inproceedings{werling2010frenet,
  author = {Werling, Moritz and Ziegler, Julius and Kammel, S{\"o}ren and Thrun, Sebastian},
  title = {\href{https://ieeexplore.ieee.org/document/5509799}{Optimal Trajectory Generation for Dynamic Street Scenarios in a {Frenet} Frame}},
  booktitle = {Proc. IEEE Int. Conf. Robot. Autom. (ICRA)},
  year = {2010},
  pages = {987--993},
  organization={IEEE}
}

@article{wolek2024engagement,
  title = {\href{https://arxiv.org/abs/2403.05480}{Sampling-Based Risk-Aware Path Planning Around Dynamic Engagement Zones}},
  author={Wolek, Artur and Weintraub, Isaac E and Von Moll, Alexander and Casbeer, David and Manyam, Satyanarayana G},
  journal={IFAC-PapersOnLine},
  volume={58},
  number={28},
  pages={594--599},
  year={2024},
  publisher={Elsevier}
}
\end{document}